\documentclass[letterpaper]{article} 
\usepackage{aaai2027}  
\usepackage[hyphens]{url}  
\usepackage{graphicx} 
\usepackage{natbib}  
\usepackage{caption} 
\usepackage{algorithm}

\usepackage{newfloat}
\usepackage{listings}
\DeclareCaptionStyle{ruled}{labelfont=normalfont,labelsep=colon,strut=off} 
\floatstyle{ruled}
\newfloat{listing}{tb}{lst}{}
\floatname{listing}{Listing}

\usepackage{amsmath}
\usepackage{amssymb}
\usepackage{multirow}
\usepackage{makecell}
\usepackage{array}
\usepackage{algorithm}
\usepackage{algpseudocode}
\usepackage{subcaption}
\usepackage{booktabs}
\usepackage{multirow}

\usepackage{xcolor}

\usepackage{array}
\usepackage{booktabs}
\usepackage{graphicx}
\usepackage{adjustbox}
\usepackage[table]{xcolor}
\definecolor{oursgray}{gray}{0.93}

\definecolor{ablationgray}{gray}{0.93}

\algrenewcommand\algorithmicrequire{\textbf{Input:}}
\algrenewcommand\algorithmicensure{\textbf{Output:}}

\newcommand{\stdsmall}[1]{%

  \kern0.05em%

  \raisebox{-0.42ex}[0pt][0pt]{%

    \scalebox{0.54}{\normalfont$\pm\,#1$}%

  }%

}

\newcommand{\mstd}[2]{\ensuremath{#1}\stdsmall{#2}}
\newcommand{\bestmstd}[2]{\ensuremath{\mathbf{#1}}\stdsmall{#2}}
\newcommand{\secondmstd}[2]{\ensuremath{\underline{#1}}\stdsmall{#2}}

\usepackage{booktabs}
\usepackage{amsthm}

\newtheorem{definition}{Definition}
\newtheorem{problem}{Problem}

\title{Evolving Structural Unfairness Diagnosis in Dynamic Recommendation Graphs via Counterfactual Learning}
\author{
    Yicong Li\textsuperscript{\rm 1,2},
    Daheng Zhu\textsuperscript{\rm 1},
    Cheng Chen\textsuperscript{\rm 1},
    Kaize Shi\textsuperscript{\rm 3},\\
    Shuaiqi Liu\textsuperscript{\rm 4},
    Shuai Xu\textsuperscript{\rm 1},
    Tianzi Zang\textsuperscript{\rm 1}\corresponding
}

\affiliations{
    \textsuperscript{\rm 1}College of Computer Science and Technology,\\
    Nanjing University of Aeronautics and Astronautics, Nanjing, China\\
    \textsuperscript{\rm 2}State Key Laboratory of Novel Software Technology, Nanjing University, P.R. China\\
    \textsuperscript{\rm 3}University of Southern Queensland, Australia\\
    \textsuperscript{\rm 4}Alibaba Token Hub, Alibaba Group, China\\
    \{liyicong, 092250225, 98177qdn, xushuai7, zangtianzi\}@nuaa.edu.cn
}

\begin{document}

\maketitle

\begin{abstract}

Dynamic recommendation systems rely on evolving user-item interaction graphs
and increasingly shape users' exposure and opportunities over time. Although
recent studies have investigated fairness-aware dynamic graph learning, most
of them focus on mitigating prediction disparity at individual snapshots,
leaving the temporal formation mechanism of unfairness insufficiently
explored. This limitation is particularly important in dynamic recommendation,
where unfairness is not merely a static outcome but can be gradually amplified
through evolving interactions, degree accumulation, and neighborhood
dependencies. However, diagnosing such evolving unfairness is challenging
because it requires distinguishing the effects of temporal structural changes
from ordinary prediction variation, identifying the stages at which disparity
emerges, and localizing the structural factors that contribute to its formation.
To address this problem, we propose CLiF-DyG, a temporal counterfactual learning
framework for diagnosing evolving unfairness in dynamic recommendations.
CLiF-DyG constructs factual and counterfactual structural trajectories within
a temporal horizon and compares their prediction distributions via energy
distance, to capture temporal diagnostic signals and learn local responsibility
scores. Experiments on three public datasets show that CLiF-DyG provides
explainable unfairness diagnosis and supports targeted structural intervention,
achieving disparity reduction while preserving competitive hit-based performance. The code is available in \url{https://anonymous.4open.science/r/CLiF-DyG/}.

\end{abstract}

\section{Introduction}
Dynamic graphs are ubiquitous in information retrieval, knowledge graphs, and recommendation systems where user-item interactions evolve over time \cite{sun2022ddgcn,dileo2024temporal,yang2024graphpro,liu2024selfgnn, cheng2024dygkt, pacl-cdr}. As these models increasingly affect exposure and opportunity, fairness has become an essential concern in dynamic graph learning \cite{li2024toward,chen2025fairdgcl}. Recent work improves fairness by regularizing predictions or adapting to temporal shifts (e.g., structural evolution bias, temporal imbalance, and trend-aware debiasing) \cite{li2024toward,chen2025fairdgcl,si2022enabling, wu2023faster, mansoury2020feedback}, but often treats unfairness as an outcome to \textit{mitigate} rather than \textit{diagnose}.

Mitigating unfairness alone is insufficient for guiding system design and policy changes, especially in dynamic recommendation scenarios.
Existing studies have investigated fairness-aware recommendation and fair dynamic graph learning. These methods typically introduce fairness regularization, adversarial debiasing, reweighting, or representation constraints to reduce performance disparities across groups. Although effective in improving fairness metrics, most existing methods focus on mitigating observed disparities at individual snapshots or final predictions. As a result, they provide limited insight into the temporal formation process of unfairness in dynamic recommendation, especially when disparities are induced by both structural group differences.

\begin{figure}[t]
  \centering \includegraphics[width=0.47\textwidth]{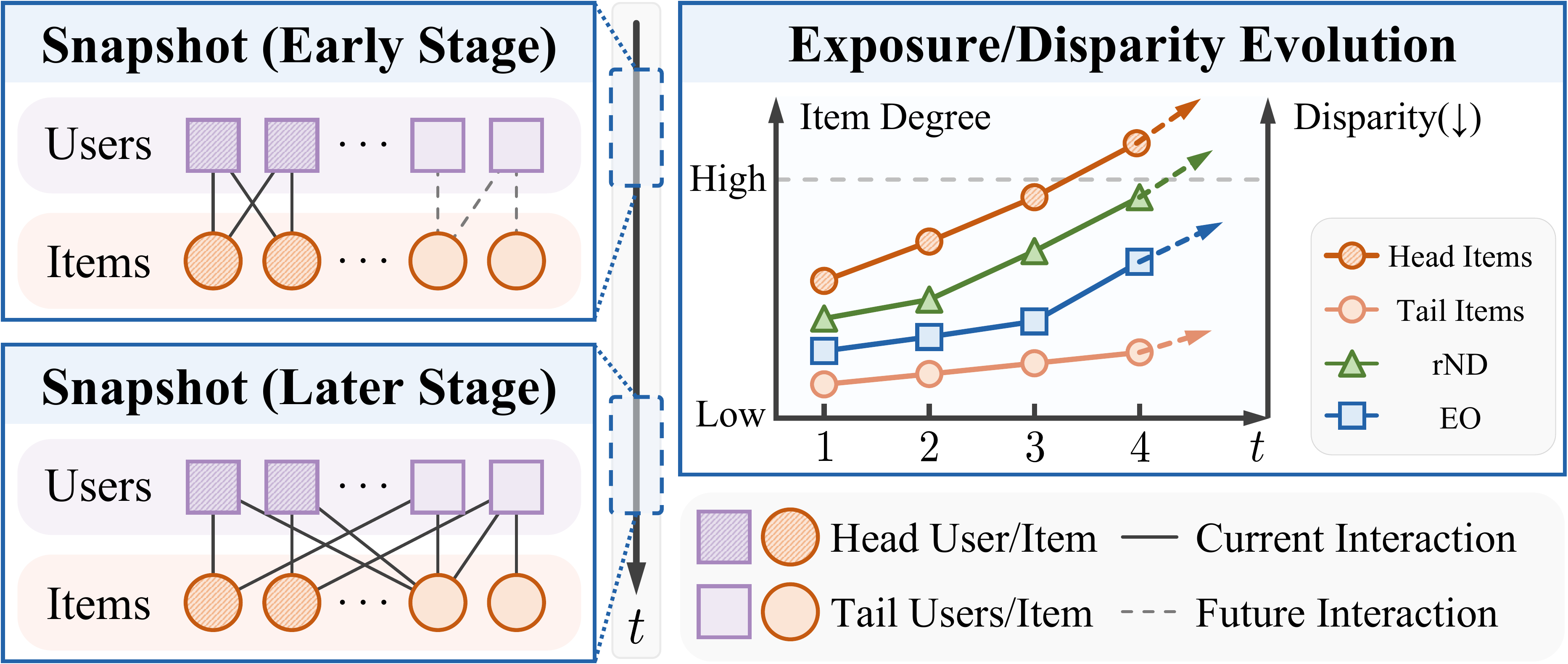}
  \caption{A toy example illustrating evolving structural unfairness over time.}\label{fig:toy_example}
\end{figure}

This limitation is particularly important in dynamic recommendation scenarios. Unlike static recommendations, unfairness may not arise abruptly at a single time step, but can gradually accumulate through evolving interactions, exposure feedback, degree growth, and neighborhood dependencies \cite{yang2023rectifying, mansoury2020feedback}. From a structural perspective, high-degree users or popular items may receive more exposure, which further increases their interaction opportunities in subsequent snapshots \cite{li2024toward, chen2025fairdgcl, zhang2022dynamic}. As illustrated in Figure \ref{fig:toy_example}, at an early stage, advantaged and disadvantaged users exhibit different interaction patterns with head and tail items, leading to structural imbalance. As the graph evolves, head items receive more interactions from advantaged users and gradually accumulate higher degrees. This accumulation further reinforces their exposure advantage in subsequent snapshots. Consequently, for disadvantaged users, tail items are progressively pushed to lower positions in the recommendation list, while head items dominate the top-ranked results. This process leads to increasing disparity over time. This motivates a diagnostic question: \textit{how does structural unfairness evolve over time, and which historical factors in the interaction graph are responsible?}

Answering this question is non-trivial due to two key challenges. First, \textbf{temporal confounding} arises because graph evolution, user behavior, exposure feedback, and model updates are coupled over time. As illustrated in Figure \ref{fig:toy_example}, the disparity observed at a later snapshot may be a delayed consequence of earlier exposure accumulation, rather than an instantaneous effect of the current graph. Second, \textbf{multi-source attribution of evolving disparity} is inherently complex. Degree evolution and neighborhood aggregation may jointly affect recommendation outcomes through dynamic message passing. Therefore, it is difficult to identify the 
historical interactions and temporal stages through which these structural effects contribute to the observed disparity.

To address these challenges, we propose \textbf{C}ounterfactual \textbf{L}earn\textbf{i}ng \textbf{F}ramework for \textbf{Dy}namic \textbf{G}raph recommendation, \textbf{CLiF-DyG}, a temporal counterfactual learning framework for diagnosing evolving unfairness in dynamic recommendations. The key idea is to reconstruct factual and counterfactual structural trajectories within a temporal horizon, so that the effect of neighborhood evolution can be isolated from ordinary prediction variation. CLiF-DyG compares factual and counterfactual prediction distributions using energy distance, to capture temporal diagnostic signals that indicate when unfairness emerges. It further derives local structural responsibility scores to identify which historical structural factors contribute to the observed disparity.

In summary, our contributions are as follows.

\begin{itemize}
    \item \textbf{A novel diagnostic perspective.} We formulate the problem of diagnosing degree-induced structural unfairness in dynamic recommendation graphs.

    \item \textbf{A temporal counterfactual diagnosis method.} We propose CLiF-DyG, which reconstructs factual and counterfactual structural trajectories within a temporal horizon.

    \item \textbf{Extensive empirical evaluation.} 
    We derive edge-time responsibility scores to localize historical structural contributors to disparity and validate the proposed CLiF-DyG on three real-world dynamic recommendation datasets, with additional attribute-based fairness analysis when sensitive labels are available.

\end{itemize}

\section{Preliminary}

\subsection{Preliminary Empirical Study}

\begin{figure*}[t]
  \centering

  \begin{subfigure}[t]{0.49\textwidth}
    \centering
    \includegraphics[
      width=\linewidth
    ]{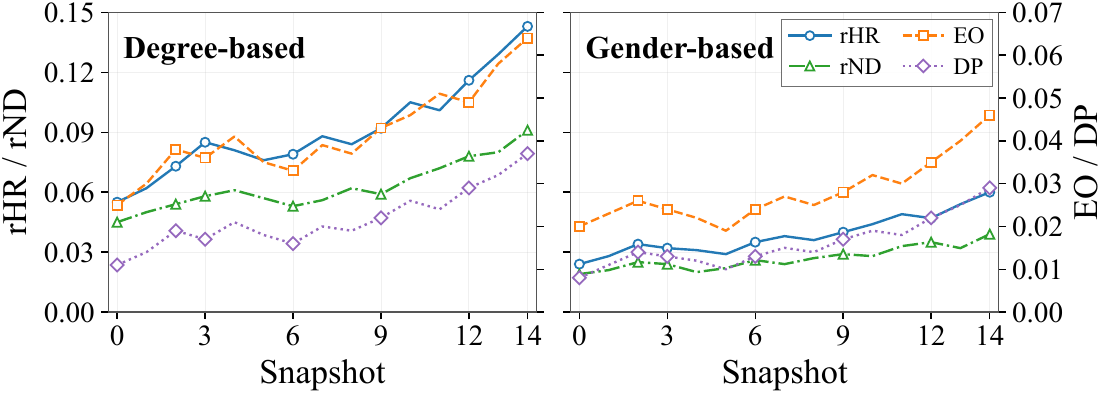}
    \caption{Temporal evolution of degree-based and gender-based disparities.}
    \label{fig:temporal_unfairness}
  \end{subfigure}
  \hfill
  \begin{subfigure}[t]{0.49\textwidth}
    \centering
    \includegraphics[
      width=\linewidth
    ]{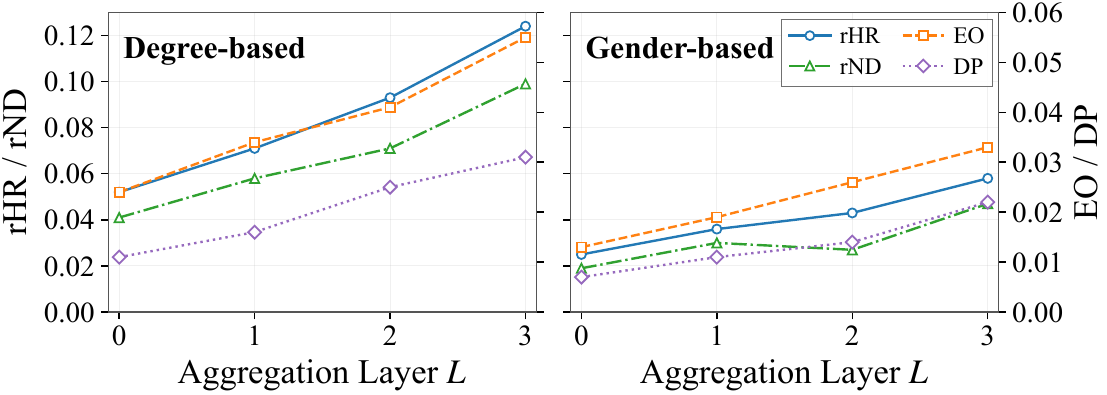}
    \caption{Disparity amplification with increasing GNN aggregation depth.}
    \label{fig:aggregation_amplification}
  \end{subfigure}

  \caption{
    Preliminary observations on dynamic recommendation unfairness.
  }
  \label{fig:preliminary_study}
\end{figure*}

We conduct a preliminary study on real-world MovieLens-1M sequential interaction data to examine the necessity of modeling recommendations as a temporally accumulated phenomenon. 
We split user-item interactions into temporal snapshots as shown on the x-axis in Figure \ref{fig:preliminary_study}. The y-axis is the disparity across four fairness metrics, DP, EO, rHR, and rND (explained in Appendix B). More assumptions and proofs are in Appendix D.

Figure \ref{fig:preliminary_study} shows two empirical observations. First, according to Figure \ref{fig:temporal_unfairness}, degree-based and attribute-based (gender) disparities evolve across temporal snapshots and may become more pronounced over time. Second, when increasing the graph aggregation depth $L$ from $1$ to $3$ in Figure \ref{fig:aggregation_amplification}, group-level disparities generally become more pronounced. This illustrates that \textbf{GNN message passing may propagate and amplify existing degree-based and attribute-based imbalance}. 
These observations motivate us to study fair dynamic recommendation \textbf{\textit{from a temporal diagnostic perspective}}. Instead of only regularizing the final predictions, it is necessary to \textit{identify which historical interactions contribute to future unfairness and selectively reduce their influence while preserving useful preference information}.

\subsection{Problem Definition}

\begin{definition}\textbf{Dynamic Structural Recommendation Setting.}
We consider a dynamic graph recommendation setting defined on a sequence of temporal snapshots $\{\mathcal{G}^{(t)}\}_{t=1}^T$. At each snapshot $t$, $\mathcal{G}^{(t)}=(\mathcal{V}^{(t)},\mathcal{E}^{(t)})$,where $\mathcal{V}^{(t)} = U^{(t)} \cup I^{(t)}$ denotes the user and item node sets, and $\mathcal{E}^{(t)} \subseteq \mathcal{V}^{(t)} \times \mathcal{V}^{(t)}$ represents observed user-item interactions.
We define the interaction history up to time $t$ as $\mathcal{H}^{(t)} = \{\mathcal{G}^{(\tau)}\}_{\tau=1}^t$. A recommendation model learns a scoring function $s_\theta(\mathbf{z}_u^{(t)},\mathbf{z}_i^{(t)} \mid \mathcal{H}^{(t)})$ through user embedding $\mathbf{z}_u^{(t)}$ and item embedding $\mathbf{z}_i^{(t)}$, to rank candidate items for each user at time $t$. We further define structural groups $G^{(t)}$ based on node degree (e.g., head vs. tail), which induce potential exposure imbalance in recommendation outcomes.
Let $\hat{y}_{u,i}^{(t)}$ denote the predicted preference score at snapshot $t$. The structural disparity is measured as
\begin{equation}
    \mathrm{Bias}(\mathcal{G}^{(t)})
=
\mathrm{dist}\!\left(
P(\hat{y}_{u,i}^{(t)} \mid G^{(t)}=0),
P(\hat{y}_{u,i}^{(t)} \mid G^{(t)}=1)
\right),
\end{equation}
where $\{G^{(t)}=0\}$ and $\{G^{(t)}=1\}$ denote two structural groups, such as tail and head groups, and $\mathrm{dist}(\cdot,\cdot)$ denotes a distributional discrepancy.
\end{definition}

\begin{problem}[Diagnosing Evolving Structural Fairness]\label{prob:diagnosis}
Given a trained recommendation model $s_\theta$ and an interaction history $\mathcal{H}^{(T)}$,
we study the problem of diagnosing evolving structural unfairness.
Specifically, for each snapshot $t$, we construct a counterfactual history $\tilde{\mathcal{H}}^{(t)}$ by intervening on structural evolution within a temporal horizon $H$, and obtain the corresponding predictions $\tilde{y}_{u,i}^{(t)} = s_\theta(\mathbf{z}_u^{(t)},\mathbf{z}_i^{(t)} \mid \tilde{\mathcal{H}}^{(t)})$ through user embedding $\mathbf{z}_u^{(t)}$ and item embedding $\mathbf{z}_i^{(t)}$.
The diagnostic objective is to quantify the structural contribution of historical interactions via
\begin{equation}
    \mathcal{D}^{(t)}
=
\mathrm{ED}\!\left(
\{\hat{y}_{u,i}^{(t)}\},
\{\tilde{y}_{u,i}^{(t)}\}
\right),
\end{equation}
where $\mathrm{ED}(\cdot,\cdot)$ denotes the energy
distance~\cite{szekely2013energy} measuring distributional discrepancy.
We further study the temporal trajectory $\{\mathcal{D}^{(t)}\}_{t=1}^T$,
which reflects how structural unfairness emerges and evolves over time.
\end{problem}

\section{Methodology}

\begin{figure*}[t]
  \centering \includegraphics[width=0.9\textwidth]{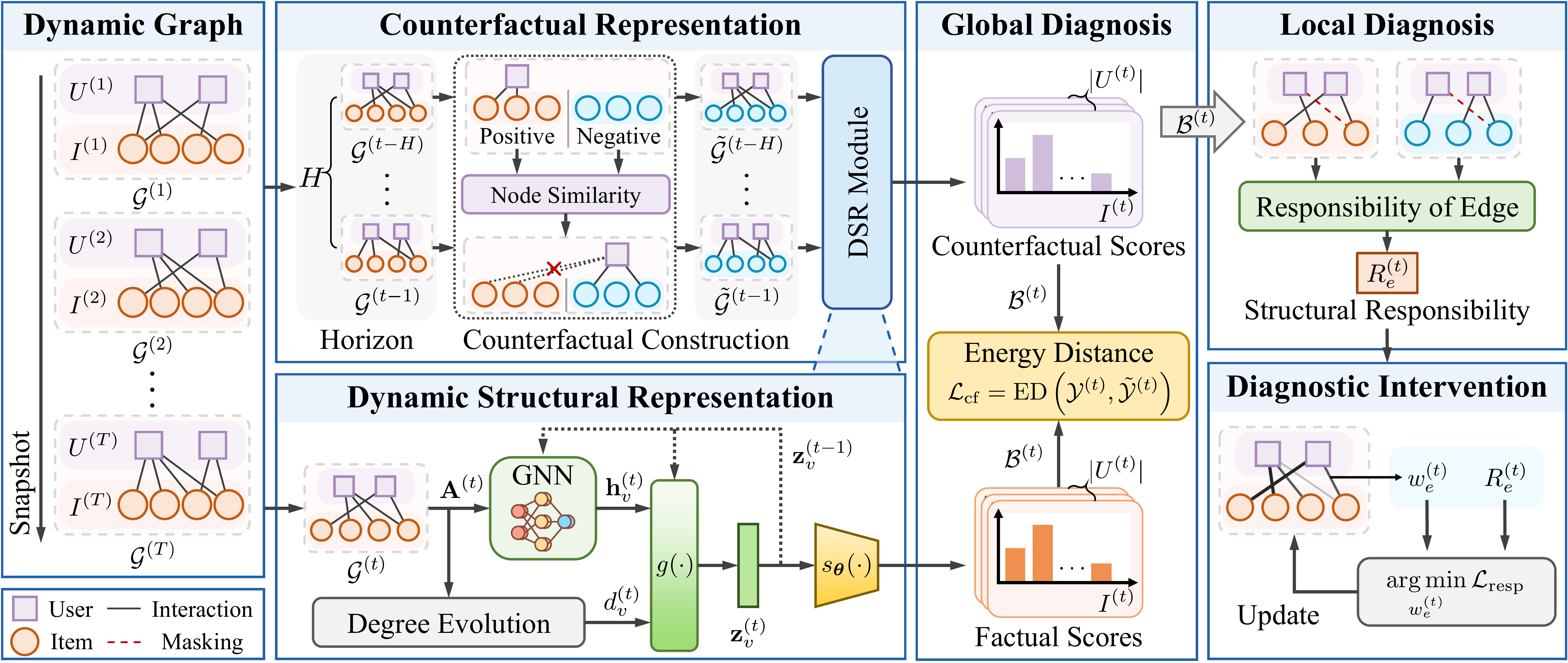}
  \caption{The overall framework of CLiF-DyG.} \label{fig:framework}
\end{figure*}

We propose CLiF-DyG, a counterfactual framework for diagnosing evolving structural unfairness in dynamic recommendation systems in Figure \ref{fig:framework}. The key idea is to construct minimally intervened counterfactual structural trajectories by modifying historical interaction structures while preserving the original recommendation context. Specifically, CLiF-DyG replaces selected historical edges with structurally similar but previously unobserved alternatives within a temporal horizon and compares the resulting counterfactual outcomes with factual predictions. This enables global diagnosis of evolving unfairness and further identifies edge-level structural responsibility for local diagnosis. Theoretical details and proofs are provided in Appendix D.

\subsection{Dynamic Structural Representation}
\label{sec:structural_state}

Existing dynamic recommendation models mainly capture evolving interactions through neighborhood aggregation, while often overlooking changes in node connectivity. We therefore incorporate degree evolution to characterize how structural advantages accumulate over time. Let $\mathbf{A}^{(t)}$ denote the adjacency matrix of snapshot $\mathcal{G}^{(t)}$. For each node $v$, its structural representation is updated as
\begin{equation}
\begin{aligned}
\mathbf{h}_{v}^{(t)}
&=
\sum_{j\in\mathcal{N}_{v}^{(t)}}
\alpha_{vj}^{(t)}\mathbf{W}\mathbf{z}_{j}^{(t-1)},
\quad
d_{v}^{(t)}
=
\sum_{j}\mathbf{A}_{vj}^{(t)},\\
\mathbf{z}_{v}^{(t)}
&=
g\!\left(
\mathbf{z}_{v}^{(t-1)},
\mathbf{h}_{v}^{(t)},
d_{v}^{(t)}
\right),
\end{aligned}
\end{equation}
where $\alpha_{vj}^{(t)}$ measures the influence of neighbor $j$ on node $v$, and $g(\cdot)$ denotes the temporal structural encoder. Although $d_v^{(t)}$ represents the degree at snapshot $t$, its sequential incorporation into the recurrent update enables $\mathbf{z}_v^{(t)}$ to capture degree evolution over time. Thus, the learned representation jointly encodes neighborhood dependencies and temporal changes in node connectivity.
For each user-item pair $(u,i)$ at time $t$, the recommendation score is computed as
\begin{equation}
\hat{y}_{u,i}^{(t)}
=
s_{\theta}\!\left(
\mathbf{z}_{u}^{(t)},
\mathbf{z}_{i}^{(t)}
\right).
\end{equation}

\subsection{Unfairness Diagnosis with Temporal Horizon}
\label{sec:counterfactual}
\noindent\textbf{Horizon Counterfactual Construction.}
To diagnose how historical structural evolution influences the recommendation outcome at time $t$, we construct counterfactual graph trajectories within a temporal horizon $H$. Let $\mathcal{W}^{(t)}$ denote the set of snapshots covered by this temporal horizon $H$ for the diagnosis at time $t$. A valid counterfactual should alter the structural factor of interest while introducing minimal changes to the original recommendation context. Direct edge deletion changes interaction intensity, whereas random rewiring may introduce substantial preference shifts, making it difficult to isolate the effect of graph structure. Therefore, for each snapshot $\mathcal{G}^{(\tau)} \in \mathcal{W}^{(t)}$, we minimally intervene on the factual graph $\mathcal{G}^{(\tau)}$ by replacing an observed interaction edge $e=(u,i)$ with an unobserved alternative edge $\tilde{e}=(u,i^{\prime})$, where item $i^{\prime}$ is structurally similar to $i$ but has not interacted with user $u$. This replacement preserves the interaction semantics while modifying the local neighborhood and its subsequent degree evolution. This provides a controlled counterfactual for structural diagnosis.

Let $\tilde{\mathcal{G}}^{(\tau)}$ denote the counterfactual graph at snapshot $\tau$. The counterfactual graph trajectory is defined as
\begin{equation}
\tilde{\mathcal{G}}^{(\le t)}
=
\left\{
\mathcal{G}^{(1)},\ldots,
\mathcal{G}^{(t-H-1)},
\tilde{\mathcal{G}}^{(t-H)},\ldots,
\tilde{\mathcal{G}}^{(t)}
\right\},
\end{equation}
where snapshots outside the temporal horizon remain unchanged. For an observed edge $(u,i)\in\mathcal{E}^{(\tau)}$, the alternative item is selected as
\begin{equation}
i^{*}
=
\arg\max_{j\in\mathcal{C}_{u}^{(\tau)}}
\operatorname{sim}
\left(
\mathbf{z}_{i}^{(\tau-1)},
\mathbf{z}_{j}^{(\tau-1)}
\right),
\end{equation}
where
$\mathcal{C}_{u}^{(\tau)}
=
\left\{
j\in I^{(\tau)}
\mid
(u,j)\notin\mathcal{E}^{(\tau)}
\right\}$
is the set of items not connected to user $u$ at snapshot $\tau$, and $\operatorname{sim}(\cdot,\cdot)$ measures node similarity. The counterfactual edge set is obtained by
\begin{equation}
\tilde{\mathcal{E}}^{(\tau)}
=
\mathcal{E}^{(\tau)}\setminus\{(u,i)\}
\cup
\{(u,i^{*})\}.
\end{equation}

The counterfactual structural representations are subsequently recomputed on
$\tilde{\mathcal{G}}^{(\le t)}$ using the same dynamic encoder as the factual trajectory. Since the replacement item is structurally similar to the original item, the factual and counterfactual trajectories differ primarily in their interaction structure rather than in item semantics. Therefore, their prediction discrepancy provides a controlled estimate of how historical neighborhood and degree evolution affect the recommendation outcome at time $t$.

\noindent\textbf{Global Diagnosis.}
To diagnose evolving structural unfairness, we perform counterfactual learning inspired by \cite{chen2024fairgap, xu2025causal}. Rather than perturbing the current graph \cite{liu2024interact, zheng2025cirec, 10.24963/ijcai.2024/784}, we intervene within a temporal horizon $H$. This design enables the diagnosis to capture how historical structural evolution influences snapshot $t$. For each item node $v$ in $\tau\in[t-H,t]$, the counterfactual state is
\begin{equation}
\tilde{\mathbf{z}}_{v}^{(\tau)}
=
g\!\left(
\tilde{\mathbf{z}}_{v}^{(\tau-1)},
\tilde{\mathbf{h}}_{v}^{(\tau)},
\tilde{d}_{v}^{(\tau)}
\right)
+
\boldsymbol{\varepsilon}_{v}^{(\tau)},
\end{equation}
where $\tilde{\mathbf{h}}_{v}^{(\tau)}$ and $\tilde{d}_{v}^{(\tau)}$ denote the neighborhood representation and degree induced by the counterfactual graph, respectively. The residual term $\boldsymbol{\varepsilon}_{v}^{(\tau)}$ is inherited from the factual trajectory to preserve non-structural temporal information. The propagation is initialized with
$\tilde{\mathbf{z}}_{v}^{(t-H-1)}=\mathbf{z}_{v}^{(t-H-1)}$, such that states preceding the intervention horizon remain factual.

The factual and counterfactual recommendation scores at time $t$ are then obtained using the same scoring function:
\begin{equation}
\hat{y}_{u,i}^{(t)}
=
s_{\theta}\!\left(
\mathbf{z}_{u}^{(t)},
\mathbf{z}_{i}^{(t)}
\right),
\qquad
\tilde{y}_{u,i}^{(t)}
=
s_{\theta}\!\left(
\mathbf{z}_{u}^{(t)},
\tilde{\mathbf{z}}_{i}^{(t)}
\right).
\end{equation}
Since recommendation outcomes are determined by the relative ordering of candidate items, we perform diagnosis over the score distributions within each minibatch. Given a minibatch $\mathcal{B}^{(t)}$, let
\begin{equation}
\mathcal{Y}^{(t)}
=
\left\{
\bar{y}_{u,i}^{(t)}
\mid
(u,i)\in\mathcal{B}^{(t)}
\right\},
\tilde{\mathcal{Y}}^{(t)}
=
\left\{
\bar{\tilde{y}}_{u,i}^{(t)}
\mid
(u,i)\in\mathcal{B}^{(t)}
\right\},
\end{equation}
denote the standardized factual and counterfactual score sets, respectively. The global diagnostic signal is defined as
\begin{equation}
\mathcal{L}_{\mathrm{cf}}
=
\mathrm{ED}\!\left(
\mathcal{Y}^{(t)},
\tilde{\mathcal{Y}}^{(t)}
\right),
\end{equation}
where $\mathrm{ED}(\cdot,\cdot)$ denotes the energy distance defined in Problem~\ref{prob:diagnosis}. A larger $\mathcal{L}_{\mathrm{cf}}$ indicates that the recommendation is more sensitive to the intervened historical structure, showing a stronger structural contribution. In implementation, $\mathcal{L}_{\mathrm{cf}}$ is accumulated over all temporal snapshots. We examine the influence of the temporal horizon $H$ in \textbf{RQ2}.

\noindent\textbf{Local Diagnosis.}
Global diagnosis measures whether historical structural interventions induce an overall distributional change in the recommendation outcomes, but it cannot determine which individual interactions account for this change. We therefore introduce local diagnosis to decompose the global discrepancy into edge-level responsibility. For each historical edge $e$ within the temporal horizon associated with time $t$, we mask message propagation along $e$ while keeping the remaining graph structure and model parameters unchanged.
Let $\hat{y}_{u,i}^{(t),\setminus e}$ and $\tilde{y}_{u,i}^{(t),\setminus e}$ denote the factual and counterfactual predictions after masking edge $e$, respectively. Given a minibatch $\mathcal{B}^{(t)}$, we quantify the influence of $e$ on the factual and counterfactual trajectories as
\begin{equation}
\begin{aligned}
\Delta_{e}^{(t)}
&=
\frac{1}{|\mathcal{B}^{(t)}|}
\sum_{(u,i)\in\mathcal{B}^{(t)}}
\left|
\hat{y}_{u,i}^{(t)}
-
\hat{y}_{u,i}^{(t),\setminus e}
\right|,\\
\tilde{\Delta}_{e}^{(t)}
&=
\frac{1}{|\mathcal{B}^{(t)}|}
\sum_{(u,i)\in\mathcal{B}^{(t)}}
\left|
\tilde{y}_{u,i}^{(t)}
-
\tilde{y}_{u,i}^{(t),\setminus e}
\right|.
\end{aligned}
\end{equation}
The edge-level structural responsibility is then defined as
\begin{equation}
R_{e}^{(t)}
=
\Delta_{e}^{(t)}
-
\tilde{\Delta}_{e}^{(t)}.
\end{equation}

The factual term measures the influence of edge $e$ along the observed structural trajectory, whereas the counterfactual term captures its influence after the historical structure has been minimally intervened upon. Their difference discounts the predictive effect shared by both trajectories and highlights the edge-specific contribution to the globally diagnosed discrepancy. A larger positive $R_{e}^{(t)}$ indicates that edge $e$ has a stronger influence on the factual outcome than on its counterfactual counterpart and is therefore more strongly associated with the observed structural unfairness.

\subsection{Diagnostic Intervention}
\label{sec:mitigating}

The framework is jointly trained with the dynamic recommendation model. Let $\mathcal{L}_{\mathrm{rec}}$ denote the recommendation loss. We incorporate the global counterfactual diagnostic loss as
\begin{equation}
\mathcal{L}_{\mathrm{base}}
=
\mathcal{L}_{\mathrm{rec}}
+
\lambda \mathcal{L}_{\mathrm{cf}},
\end{equation}
where $\lambda$ controls the contribution of the counterfactual alignment term.
To validate the edge-level diagnosis, we assign each edge $e\in\mathcal{E}^{(t)}$ an adaptive retention weight $w_{e}^{(t)}\in[0,1]$, guided by its responsibility score $R_{e}^{(t)}$. The intervention objective is defined as
\begin{equation}
\begin{aligned}
\mathcal{L}_{\mathrm{resp}}
={}&
\beta
\sum_{t=1}^{T}
\sum_{e\in\mathcal{E}^{(t)}}
R_{e}^{(t)}w_{e}^{(t)}
+
\gamma
\sum_{t=1}^{T}
\sum_{e\in\mathcal{E}^{(t)}}
\left(1-w_{e}^{(t)}\right) \\
&+
\eta
\sum_{t=2}^{T}\,\,
\sum_{e\in(\mathcal{E}^{(t)}\cap\mathcal{E}^{(t-1)})}
\left(w_{e}^{(t)}-w_{e}^{(t-1)}\right)^{2},
\end{aligned}
\end{equation}
where $\beta$, $\gamma$, and $\eta$ control responsibility-guided suppression, intervention sparsity, and temporal smoothness, respectively. The overall objective is
$\mathcal{L}=\mathcal{L}_{\mathrm{base}}+\mathcal{L}_{\mathrm{resp}}$.
During message passing, the message transmitted along edge $e$ at time $t$ is modulated as
$\mathbf{m}_{e}^{(t)}\leftarrow w_{e}^{(t)}\mathbf{m}_{e}^{(t)}$.
Minimizing $\mathcal{L}_{\mathrm{resp}}$ assigns smaller weights to edges with larger positive responsibility scores, while the sparsity term limits unnecessary interventions and the smoothness term prevents abrupt changes across adjacent snapshots. The resulting changes in structural disparity provide intervention-based validation of whether the diagnosed edges contribute to the observed unfairness.

\subsection{Time Complexity}

Let $|\mathcal{E}^{(t)}|$ denote the number of edges at snapshot $t$, $H$ the temporal horizon, and $K^{(t)}$ the number of edges considered for local diagnosis. With fixed representation dimensionality and GNN depth, factual and counterfactual propagation require $O(H|\mathcal{E}^{(t)}|)$ time. Computing edge-level responsibility incurs an additional $O(K^{(t)} H|\mathcal{E}^{(t)}|)$ cost when each candidate edge is masked separately. Therefore, the overall time complexity per snapshot is $O\!\left((K^{(t)}+1)H|\mathcal{E}^{(t)}|\right)$.
In practice, both $H$ and the sampled edge set $K^{(t)}$ are small, so the overhead remains approximately linear in graph size.

\section{Experiments}\label{sec:exp}

\subsection{Experiment Settings}

\subsubsection{Datasets}

\begin{table}[t]
\centering
\begin{tabular}{lcccc}
\toprule
Dataset & $T$ & $|U|$ & $|I|$ & Sensitive Label \\
\midrule
Amazon
& 5  & 4,600 & 36,663 &  - \\
ML-1M      
& 15 & 6,040 & 3,706  & Gender\\
Yelp
& 15 & 30,431 & 20,033 & Gender\\
\bottomrule
\end{tabular}
\caption{Statistics of three experimental datasets.}
\vspace{-1em}
\label{tab:dataset}
\end{table}

We conduct experiments on three public recommendation datasets:
the Automotive category of the Amazon Product Reviews dataset (Amazon) \cite{hou2024bridging},
the MovieLens-1M Dataset (ML-1M) \cite{harper2015movielens},
and the Yelp Open Dataset (Yelp).
Amazon contains user-item interactions from 09 Aug 2006 to 12 Aug 2007 and is partitioned into 5 temporal snapshots.
ML-1M contains ratings recorded from 25 April 2000 to
28 February 2003 (UTC). We partition these ratings into
15 temporal snapshots. Yelp contains user-business interactions from 01 Jan 2019 to 31 Dec 2023 and is partitioned into 15 temporal snapshots.

\subsubsection{Baselines}
We compare CLiF-DyG with \textbf{dynamic graph recommendation baselines}, including SASRec \cite{kang2018self}, GCL4SR \cite{zhang2022enhancing}, SHT \cite{xia2022self}, and \textbf{dynamic graph fairness methods}, including FairDGE \cite{li2024toward}, FairSAD \cite{fairsad}, TailGNN \cite{liu2021tail}, DegFairGNN \cite{liu2023generalized}, and FairSIN \cite{yang2024fairsin}, TADA \cite{tada}, FairDDA \cite{fairdda}, BASRec \cite{basrec}.

\noindent
\subsubsection{Implementation details}
All methods follow the same temporal protocol, negative sampling strategy, and group definitions, with details provided in Appendix A. 
For fairness evaluation, we consider both structure-based and attribute-based bias groups. Following common practice in fair recommendation, the top 10\% users/items by degree are treated as the head group, while the remaining users/items are treated as the tail group. We additionally divide users/items according to the corresponding \textit{sensitive attribute}.

\noindent
\subsubsection{Evaluation Metrics}
We evaluate recommendation utility using HR and F1 at $k\in\{15,20\}$. Fairness is assessed using the ranking-based metrics rHR and rND \cite{yang2017measuring,mansoury2023fairness,li2024toward}, together with the probability-based metrics EO and DP \cite{song2022guide}. Lower values of all fairness metrics indicate smaller group disparities. Detailed definitions are provided in Appendix B.

\subsection{Research Questions}
We evaluate CLiF-DyG through five research questions. \textbf{\textit{RQ1}}: 
How does CLiF-DyG perform in recommendation utility and fairness compared with representative baselines?
\textbf{\textit{RQ2}}: What is the contribution of each component and temporal horizon?
\textbf{\textit{RQ3}}: Can CLiF-DyG identify the historical interactions that contribute to structural unfairness and support effective intervention?
\textbf{\textit{RQ4}}: Does CLiF-DyG generalize to attribute-based fairness settings? (in Appendix)
\textbf{\textit{RQ5}}: How sensitive is the model to key hyperparameters? (in Appendix)

\subsection{Baseline Comparison (RQ1)}

\begin{table*}[t]

  \centering

  \begingroup

  \footnotesize

  \setlength{\tabcolsep}{3.1pt}

  \renewcommand{\arraystretch}{1.10}

  \setlength{\aboverulesep}{0.55ex}

  \setlength{\belowrulesep}{0.55ex}

  \begin{adjustbox}{max width=\textwidth,center}
  \begin{tabular}{@{}>{\centering\arraybackslash}p{1.05cm}lcccccccc@{}}

    \toprule

    \textbf{Dataset}

    & \textbf{Method}

    & HR@15$\uparrow$

    & HR@20$\uparrow$

    & F1@15$\uparrow$

    & F1@20$\uparrow$

    & rHR$\downarrow$

    & rND$\downarrow$

    & EO$\downarrow$

    & DP$\downarrow$ \\

    \midrule

    \multirow[c]{12}{1.45cm}{\shortstack[c]{Amazon}}

            & SASRec
    & \mstd{0.0707}{0.0009}
    & \mstd{0.0800}{0.0006}
    & \mstd{0.0088}{0.0001}
    & \mstd{0.0076}{0.0001}
    & \mstd{0.2979}{0.0081}
    & \mstd{0.0689}{0.0018}
    & \mstd{0.3276}{0.0106}
    & \mstd{0.2978}{0.0058} \\
    
    & GCL4SR
    & \mstd{0.0433}{0.0008}
    & \mstd{0.0530}{0.0005}
    & \mstd{0.0054}{0.0001}
    & \mstd{0.0051}{0.0001}
    & \mstd{0.1790}{0.0050}
    & \secondmstd{0.0414}{0.0010}
    & \mstd{0.1949}{0.0072}
    & \mstd{0.1753}{0.0049} \\
    
    & SHT
    & \mstd{0.0435}{0.0006}
    & \mstd{0.0511}{0.0005}
    & \mstd{0.0054}{0.0001}
    & \mstd{0.0049}{0.0001}
    & \mstd{0.2171}{0.0027}
    & \mstd{0.0502}{0.0005}
    & \mstd{0.1790}{0.0052}
    & \mstd{0.2165}{0.0022} \\
    
    & TailGNN
    & \mstd{0.0526}{0.0007}
    & \mstd{0.0611}{0.0012}
    & \mstd{0.0066}{0.0001}
    & \mstd{0.0058}{0.0001}
    & \mstd{0.2417}{0.0108}
    & \mstd{0.0559}{0.0024}
    & \mstd{0.2426}{0.0111}
    & \mstd{0.2381}{0.0123} \\
    
    & FairDGE
    & \mstd{0.0784}{0.0015}
    & \mstd{0.0986}{0.0010}
    & \mstd{0.0098}{0.0002}
    & \mstd{0.0094}{0.0001}
    & \secondmstd{0.1369}{0.0021}
    & \mstd{0.1017}{0.0027}
    & \bestmstd{0.0126}{0.0004}
    & \bestmstd{0.0083}{0.0003} \\
    
    & FairSAD
    & \mstd{0.0824}{0.0029}
    & \mstd{0.1126}{0.0023}
    & \mstd{0.0103}{0.0004}
    & \mstd{0.0107}{0.0002}
    & \mstd{0.8901}{0.0269}
    & \mstd{0.2060}{0.0035}
    & \mstd{0.5900}{0.0099}
    & \mstd{0.8901}{0.0251} \\
    
    & DegFair
    & \mstd{0.0765}{0.0027}
    & \mstd{0.0852}{0.0045}
    & \mstd{0.0096}{0.0003}
    & \mstd{0.0081}{0.0004}
    & \mstd{0.3643}{0.0123}
    & \mstd{0.0843}{0.0051}
    & \mstd{0.3690}{0.0126}
    & \mstd{0.3503}{0.0161} \\
    
    & FairSIN
    & \mstd{0.0574}{0.0011}
    & \mstd{0.0678}{0.0016}
    & \mstd{0.0072}{0.0001}
    & \mstd{0.0065}{0.0001}
    & \mstd{0.2402}{0.0045}
    & \mstd{0.0556}{0.0009}
    & \mstd{0.2667}{0.0032}
    & \mstd{0.2362}{0.0037} \\
    
    & TADA
    & \mstd{0.1026}{0.0013}
    & \secondmstd{0.1161}{0.0028}
    & \mstd{0.0128}{0.0002}
    & \secondmstd{0.0111}{0.0003}
    & \mstd{0.5249}{0.0062}
    & \mstd{0.1215}{0.0019}
    & \mstd{0.5491}{0.0074}
    & \mstd{0.5249}{0.0088} \\
    
    & FairDDA
    & \mstd{0.0472}{0.0004}
    & \mstd{0.0559}{0.0014}
    & \mstd{0.0059}{0.0001}
    & \mstd{0.0053}{0.0001}
    & \mstd{0.2006}{0.0064}
    & \mstd{0.0464}{0.0039}
    & \mstd{0.1857}{0.0047}
    & \mstd{0.1995}{0.0067} \\
    
    & BASRec
    & \bestmstd{0.1122}{0.0026}
    & \bestmstd{0.1250}{0.0045}
    & \bestmstd{0.0140}{0.0003}
    & \bestmstd{0.0119}{0.0004}
    & \mstd{0.5510}{0.0084}
    & \mstd{0.1275}{0.0031}
    & \mstd{0.6070}{0.0191}
    & \mstd{0.5510}{0.0055} \\
    
    \rowcolor{oursgray}
    & \textbf{Ours}
    & \secondmstd{0.1032}{0.0016}
    & \mstd{0.1147}{0.0023}
    & \secondmstd{0.0129}{0.0002}
    & \mstd{0.0109}{0.0002}
    & \bestmstd{0.0187}{0.0007}
    & \bestmstd{0.0234}{0.0009}
    & \secondmstd{0.0129}{0.0004}
    & \secondmstd{0.0169}{0.0002} \\

    \specialrule{0.55pt}{2.2pt}{2.2pt}

    \multirow[c]{12}{*}{\shortstack[c]{ML-1M}}

            & SASRec
    & \mstd{0.1200}{0.0018}
    & \mstd{0.1400}{0.0013}
    & \mstd{0.0150}{0.0002}
    & \mstd{0.0133}{0.0001}
    & \mstd{0.2500}{0.0049}
    & \mstd{0.1500}{0.0032}
    & \mstd{0.0160}{0.0005}
    & \mstd{0.0110}{0.0004} \\
    
    & GCL4SR
    & \mstd{0.0430}{0.0011}
    & \mstd{0.0550}{0.0008}
    & \mstd{0.0054}{0.0001}
    & \mstd{0.0052}{0.0001}
    & \mstd{0.2200}{0.0037}
    & \mstd{0.1300}{0.0020}
    & \mstd{0.0150}{0.0006}
    & \mstd{0.0100}{0.0003} \\
    
    & SHT
    & \mstd{0.0550}{0.0009}
    & \mstd{0.0700}{0.0014}
    & \mstd{0.0069}{0.0001}
    & \mstd{0.0067}{0.0001}
    & \mstd{0.1618}{0.0026}
    & \mstd{0.1186}{0.0028}
    & \mstd{0.0164}{0.0005}
    & \mstd{0.0113}{0.0004} \\
    
    & TailGNN
    & \mstd{0.1252}{0.0017}
    & \mstd{0.1580}{0.0012}
    & \mstd{0.0157}{0.0002}
    & \mstd{0.0150}{0.0001}
    & \mstd{0.2018}{0.0041}
    & \mstd{0.2619}{0.0067}
    & \mstd{0.0498}{0.0014}
    & \mstd{0.0296}{0.0010} \\
    
    & FairDGE
    & \mstd{0.0580}{0.0010}
    & \mstd{0.0740}{0.0013}
    & \mstd{0.0073}{0.0001}
    & \mstd{0.0070}{0.0001}
    & \mstd{0.1566}{0.0024}
    & \mstd{0.1118}{0.0016}
    & \secondmstd{0.0142}{0.0004}
    & \secondmstd{0.0095}{0.0003} \\
    
    & FairSAD
    & \mstd{0.1195}{0.0019}
    & \mstd{0.1508}{0.0014}
    & \mstd{0.0149}{0.0002}
    & \mstd{0.0144}{0.0001}
    & \mstd{0.1519}{0.0029}
    & \mstd{0.3819}{0.0083}
    & \mstd{0.1217}{0.0031}
    & \mstd{0.0649}{0.0022} \\
    
    & DegFair
    & \mstd{0.0898}{0.0013}
    & \mstd{0.1089}{0.0010}
    & \mstd{0.0112}{0.0002}
    & \mstd{0.0104}{0.0001}
    & \secondmstd{0.1466}{0.0017}
    & \mstd{0.3592}{0.0071}
    & \mstd{0.0696}{0.0020}
    & \mstd{0.0198}{0.0007} \\
    
    & FairSIN
    & \mstd{0.1428}{0.0020}
    & \mstd{0.1699}{0.0016}
    & \mstd{0.0179}{0.0003}
    & \mstd{0.0162}{0.0002}
    & \mstd{0.2316}{0.0044}
    & \mstd{0.2234}{0.0048}
    & \mstd{0.0486}{0.0012}
    & \mstd{0.0319}{0.0010} \\
    
    & TADA
    & \mstd{0.3054}{0.0019}
    & \mstd{0.3580}{0.0030}
    & \mstd{0.0382}{0.0002}
    & \mstd{0.0341}{0.0003}
    & \mstd{0.2616}{0.0035}
    & \bestmstd{0.0605}{0.0008}
    & \mstd{0.2119}{0.0029}
    & \mstd{0.2476}{0.0038} \\
    
    & FairDDA
    & \mstd{0.2268}{0.0041}
    & \mstd{0.2698}{0.0057}
    & \mstd{0.0284}{0.0005}
    & \mstd{0.0257}{0.0005}
    & \mstd{0.8690}{0.0304}
    & \mstd{0.2011}{0.0070}
    & \mstd{0.4350}{0.2876}
    & \mstd{0.5633}{0.4056} \\
    
    & BASRec
    & \bestmstd{0.3645}{0.0153}
    & \bestmstd{0.4203}{0.0126}
    & \bestmstd{0.0456}{0.0019}
    & \bestmstd{0.0400}{0.0012}
    & \mstd{0.6351}{0.0106}
    & \mstd{0.1469}{0.0025}
    & \mstd{0.5955}{0.0111}
    & \mstd{0.6325}{0.0105} \\
    
    \rowcolor{oursgray}
    & \textbf{Ours}
    & \secondmstd{0.3308}{0.0015}
    & \secondmstd{0.3730}{0.0018}
    & \secondmstd{0.0414}{0.0002}
    & \secondmstd{0.0355}{0.0002}
    & \bestmstd{0.1408}{0.0012}
    & \secondmstd{0.0857}{0.0011}
    & \bestmstd{0.0113}{0.0003}
    & \bestmstd{0.0074}{0.0002} \\
    \specialrule{0.55pt}{2.2pt}{2.2pt}

    \multirow[c]{12}{*}{Yelp}

        & SASRec
    & \mstd{0.0915}{0.0018}
    & \mstd{0.1068}{0.0021}
    & \mstd{0.0114}{0.0002}
    & \mstd{0.0102}{0.0002}
    & \mstd{0.1520}{0.0064}
    & \mstd{0.0584}{0.0025}
    & \mstd{0.0540}{0.0041}
    & \mstd{0.1286}{0.0069} \\
    
    & GCL4SR
    & \mstd{0.0960}{0.0024}
    & \mstd{0.1120}{0.0028}
    & \mstd{0.0120}{0.0003}
    & \mstd{0.0107}{0.0003}
    & \mstd{0.1358}{0.0058}
    & \mstd{0.0521}{0.0022}
    & \mstd{0.0465}{0.0036}
    & \mstd{0.1124}{0.0061} \\
    
    & SHT
    & \mstd{0.0872}{0.0015}
    & \mstd{0.1016}{0.0019}
    & \mstd{0.0109}{0.0002}
    & \mstd{0.0097}{0.0002}
    & \mstd{0.1186}{0.0049}
    & \mstd{0.0459}{0.0019}
    & \mstd{0.0392}{0.0032}
    & \mstd{0.0968}{0.0052} \\
    
    & TailGNN
    & \mstd{0.0788}{0.0021}
    & \mstd{0.0924}{0.0025}
    & \mstd{0.0099}{0.0003}
    & \mstd{0.0088}{0.0002}
    & \mstd{0.1014}{0.0073}
    & \mstd{0.0398}{0.0028}
    & \mstd{0.0338}{0.0044}
    & \mstd{0.0815}{0.0071} \\
    
    & FairDGE
    & \mstd{0.0846}{0.0022}
    & \mstd{0.0988}{0.0027}
    & \mstd{0.0106}{0.0003}
    & \mstd{0.0094}{0.0003}
    & \mstd{0.0876}{0.0051}
    & \mstd{0.0347}{0.0021}
    & \mstd{0.0285}{0.0034}
    & \mstd{0.0689}{0.0057} \\
    
    & FairSAD
    & \mstd{0.0744}{0.0026}
    & \mstd{0.0870}{0.0031}
    & \mstd{0.0093}{0.0003}
    & \mstd{0.0083}{0.0003}
    & \mstd{0.0952}{0.0068}
    & \mstd{0.0371}{0.0026}
    & \mstd{0.0314}{0.0039}
    & \mstd{0.0736}{0.0064} \\
    
    & DegFair
    & \mstd{0.0698}{0.0034}
    & \mstd{0.0816}{0.0038}
    & \mstd{0.0087}{0.0004}
    & \mstd{0.0078}{0.0004}
    & \mstd{0.0824}{0.0081}
    & \mstd{0.0328}{0.0031}
    & \mstd{0.0291}{0.0050}
    & \mstd{0.0642}{0.0078} \\
    
    & FairSIN
    & \mstd{0.0776}{0.0019}
    & \mstd{0.0910}{0.0022}
    & \mstd{0.0097}{0.0002}
    & \mstd{0.0087}{0.0002}
    & \mstd{0.0768}{0.0046}
    & \mstd{0.0305}{0.0018}
    & \mstd{0.0262}{0.0031}
    & \mstd{0.0587}{0.0049} \\
    
    & TADA
    & \mstd{0.1016}{0.0017}
    & \mstd{0.1186}{0.0022}
    & \mstd{0.0127}{0.0002}
    & \mstd{0.0113}{0.0002}
    & \mstd{0.1615}{0.0069}
    & \mstd{0.0627}{0.0027}
    & \mstd{0.0528}{0.0043}
    & \mstd{0.1372}{0.0074} \\
    
    & FairDDA
    & \mstd{0.0752}{0.0028}
    & \mstd{0.0880}{0.0033}
    & \mstd{0.0094}{0.0004}
    & \mstd{0.0084}{0.0003}
    & \secondmstd{0.0712}{0.0059}
    & \secondmstd{0.0286}{0.0024}
    & \secondmstd{0.0251}{0.0038}
    & \secondmstd{0.0524}{0.0062} \\
    
    & BASRec
    & \bestmstd{0.1054}{0.0026}
    & \bestmstd{0.1230}{0.0030}
    & \bestmstd{0.0132}{0.0003}
    & \bestmstd{0.0117}{0.0003}
    & \mstd{0.1736}{0.0078}
    & \mstd{0.0674}{0.0030}
    & \mstd{0.0586}{0.0048}
    & \mstd{0.1491}{0.0083} \\
    
    \rowcolor{oursgray}
    & \textbf{Ours}
    & \secondmstd{0.1036}{0.0019}
    & \secondmstd{0.1212}{0.0024}
    & \secondmstd{0.0130}{0.0002}
    & \secondmstd{0.0115}{0.0002}
    & \bestmstd{0.0418}{0.0026}
    & \bestmstd{0.0179}{0.0011}
    & \bestmstd{0.0146}{0.0020}
    & \bestmstd{0.0218}{0.0031} \\

    \bottomrule
\end{tabular}
\end{adjustbox}

\endgroup
  \caption{Performance and fairness comparison on three dynamic recommendation datasets. }
  \label{tab:main-results}
\end{table*}

As shown in Table \ref{tab:main-results}, the best numerical result is boldfaced and the second-best result is underlined. 
CLiF-DyG achieves competitive ranking performance across datasets and obtains the best or top results on several utility metrics.
In terms of fairness (rHR, rND, EO, DP), it consistently reduces disparity compared with high-performing methods such as SASRec and GCL4SR, while maintaining competitive accuracy relative to existing fairness-aware approaches. These results demonstrate that jointly modeling global structural evolution and local bias attribution through counterfactual learning enables \textbf{more precise diagnosis and targeted mitigation of evolving unfairness} in dynamic recommendation systems.
We also extend the baseline comparison to attribute-based fairness on ML-1M and Yelp datasets in Appendix C.1.

\subsection{Ablation Study (RQ2)}

\begin{table*}[t]
  \centering
  \footnotesize
  \setlength{\tabcolsep}{1.6pt}
  \newcommand{\abchg}[2]{#1{\scriptsize\,#2\%}}

  \begin{tabular}{>{\centering\arraybackslash}m{1.7cm}|lcc|cc|cc|cc}
    \toprule
    \multirow{2}{*}{\textbf{Category}}
    & \multirow{2}{*}{\textbf{Variant}}
    & \multicolumn{4}{c|}{\textbf{Amazon Automotive}}
    & \multicolumn{4}{c}{\textbf{MovieLens-1M}} \\
    &
    & HR@20$\uparrow$
    & NDCG@20$\uparrow$
    & rND$\downarrow$
    & EO$\downarrow$
    & HR@20$\uparrow$
    & NDCG@20$\uparrow$
    & rND$\downarrow$
    & EO$\downarrow$ \\
    \midrule

    \rowcolor{oursgray}
    \cellcolor{white} Full
    & CLiF-DyG
    & \textbf{0.1147}
    & \textbf{0.0580}
    & \textbf{0.0234}
    & \textbf{0.0129}
    & \textbf{0.3730}
    & \textbf{0.2240}
    & \textbf{0.0857}
    & \textbf{0.0113} \\

    & w/o $\mathcal{L}_{\mathrm{cf}}$
    & \abchg{0.1201}{+4.7}
    & \abchg{0.0623}{+7.4}
    & \abchg{0.0198}{-15.4}
    & \abchg{0.0201}{+55.8}
    & \abchg{0.3924}{+5.2}
    & \abchg{0.2540}{+13.4}
    & \abchg{0.1796}{+109.6}
    & \abchg{0.0080}{-29.0} \\

    \multirow[c]{-2}{*}{Loss variants}
    & w/o $\mathcal{L}_{\mathrm{resp}}$
    & \abchg{0.1137}{-0.9}
    & \abchg{0.0621}{+7.0}
    & \abchg{0.0201}{-14.1}
    & \abchg{0.0209}{+62.2}
    & \abchg{0.4733}{+26.9}
    & \abchg{0.2372}{+5.9}
    & \abchg{0.2021}{+135.8}
    & \abchg{0.0059}{-47.4} \\

    \rowcolor{oursgray}
    \cellcolor{white}
    & $H{=}2$
    & \abchg{0.0801}{-30.2}
    & \abchg{0.0518}{-10.7}
    & \abchg{0.0244}{+4.3}
    & \abchg{0.0076}{-41.2}
    & \abchg{0.3596}{-3.6}
    & \abchg{0.2258}{+0.8}
    & \abchg{0.1097}{+28.0}
    & \abchg{0.0125}{+11.0} \\

    \rowcolor{oursgray}
    \cellcolor{white}
    \multirow[c]{-2}{*}{\shortstack[c]{Temporal\\horizon}}
    & $H{=}3$
    & \abchg{0.1064}{-7.2}
    & \abchg{0.0592}{+2.0}
    & \abchg{0.0252}{+7.7}
    & \abchg{0.0193}{+49.6}
    & \abchg{0.3499}{-6.2}
    & \abchg{0.2222}{-0.8}
    & \abchg{0.0855}{-0.2}
    & \abchg{0.0129}{+13.8} \\
    \bottomrule
  \end{tabular}

  \caption{Ablation results on \textbf{Amazon Automotive} and
\textbf{MovieLens-1M}. Numbers in small font denote
relative changes (\%).}
  \label{tab:auto-ablation}
\end{table*}

To understand the contribution of each component, we conduct ablation experiments on two datasets in \ref{tab:auto-ablation}. We compare the full model with four variants: removing the counterfactual loss $\mathcal{L}_{\mathrm{cf}}$, removing the fairness regularization $\mathcal{L}_{\mathrm{resp}}$, and varying the temporal horizon $H \in \{2,3\}$. 
Removing either the counterfactual loss $\mathcal{L}_{\mathrm{cf}}$ or the responsibility-guided regularization $\mathcal{L}_{\mathrm{resp}}$ noticeably worsens the fairness metrics, indicating that both objectives are essential for controlling disparity. 
For the temporal horizon, the optimal choice depends on dataset dynamics. 
Amazon Automotive has only five snapshots, and increasing $H$ introduces outdated signals that reduce accuracy and destabilize fairness.
In contrast, MovieLens-1M has longer temporal evolution, where moderate horizons remain stable while overly large horizons slightly worsen fairness.

\subsection{Effectiveness of Unfairness Diagnosis (RQ3)}
\begin{table}[t]
\centering
\footnotesize
\setlength{\tabcolsep}{0.5pt}
\begin{tabular}{lccccc}
\toprule
\multicolumn{6}{l}{\fontsize{7.5pt}{8.5pt}\selectfont \textbf{Step 1: Diagnosis Effectiveness }\textcolor{gray}{ \scriptsize -- Removing diagnosed nodes reduces disparity}} \\
\midrule
Setting & HR@20 & NDCG@20 & PREC@20 & rND$\downarrow$ & EO$\downarrow$ \\
Before & 0.3730 & 0.2240 & 0.0187 & 0.0857 & 0.0113 \\
After & 0.3680 & 0.2224 & 0.0184 & 0.0721 & 0.0085 \\
Change (\%) & -1.34 & -0.71 & -1.60 & -15.87 & -24.78 \\

\midrule

\multicolumn{6}{l}{\fontsize{7.5pt}{8.5pt}\selectfont\textbf{Step 2: Structural Attribution }\textcolor{gray}{ \scriptsize -- Identify responsible structural nodes}}  \\

\midrule
Node ID  & $\Delta$HR@20 & $\Delta$NDCG@20 & Sens & $\Delta$rND & $\Delta$EO \\
3946  & +0.0015 & +0.0009 & 0.71 & +0.0098 & +0.0019 \\
0880  & +0.0009 & +0.0006 & 0.66 & +0.0062 & +0.0012 \\
0147  & +0.0006 & +0.0004 & 0.63 & +0.0047 & +0.0010 \\
\midrule

\multicolumn{6}{l}{\fontsize{7.5pt}{8.5pt}\selectfont\textbf{Step 3: Behavioral Correction }\textcolor{gray}{ \scriptsize -- Affected users receive corrected rankings}} \\
\midrule
User &  Rank$_{{\mathrm{bef}}}$ & Rank$_{{\mathrm{af}}}$ & $\Delta$Rank & Score$_{{\mathrm{bef}}}$ & Score$_{{\mathrm{af}}}$ \\
u$_{1023}$ (sens)  & 48 & 11 & -37 & 0.421 & 0.587 \\
u$_{2318}$ (non)   & 33 & 18 & -15 & 0.463 & 0.539 \\
u$_{0775}$ (sens)  & 62 & 24 & -38 & 0.392 & 0.548 \\
\bottomrule
\end{tabular}
\caption{Validate the effectiveness of diagnosis.}
\label{tab:case-study}
\end{table}

\begin{figure}[t]
  \centering \includegraphics[width=0.47\textwidth]{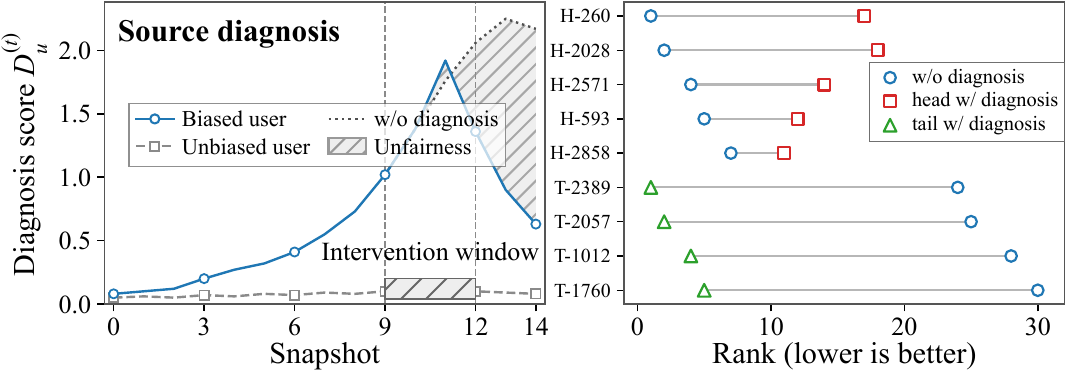}
  \caption{A case study showing effectiveness of diagnosis.}\label{fig:case_study_exp}
  \vspace{-0.5em}
\end{figure}

Table \ref{tab:case-study} and Figure \ref{fig:case_study_exp} both validate the effectiveness of diagnosis and intervention for fairness.

\noindent\textbf{Quantitative Validation.}
In Table \ref{tab:case-study}, \textbf{Step 1} removes three interactions with the highest responsibility scores for each user, mitigating unfairness with only minor utility loss.
For \textbf{Step 2}, we randomly sample three
items with high responsibility scores $R_{e}^{(t)}$ and report their sensitive-user interaction ratios (\textit{sens}) and marginal effects on the fairness metrics. \textit{sens} denotes the proportion of an item's interactions contributed by sensitive users. The diagnosed source nodes exhibit larger marginal effects on disparity and higher sensitive-user participation, showing the validity of the structural attribution.
\textbf{Step 3} further shows that removing the diagnosed sources improves the ranks and scores of ground-truth items, showing the intervention effect.

\noindent\textbf{Case Study.} Figure \ref{fig:case_study_exp} shows that CLiF-DyG identifies the source of unfairness through the diagnosis score $D_u^{(t)}$ (y-axis) within the temporal horizon $[10,12]$ (x-axis). It then assigns smaller weights to interactions with larger positive responsibility scores to mitigate the diagnosed unfairness. As shown in the right subfigure, the intervention narrows the ranking gap (x-axis) between head and tail items (y-axis).

\section{Related Work}

\subsection{Fairness in Dynamic Graphs}
Graph-based models are widely deployed in evolving systems
\cite{zhang2022dynamic,zheng2022instant,qian2024mdgnn}, including knowledge
reasoning \cite{chen2024local,chen2025cogntke,chen2025dual,zhao2026stk} and
spatiotemporal recommendation \cite{chen2025next,zhao2025spatial}.
Existing graph fairness methods \cite{chen2024fairness} improve cumulative
fairness \cite{tang2023tier,du2024long,si2022enabling} or adapt to structural
changes \cite{li2024toward,gu2026fairtcd}. In recommendation, related studies
examine exposure and popularity
\cite{fabbri2022exposure,pisani2025longitudinal,pacl-cdr},
user interests and intent \cite{cai2025interest,sang2025intentgraph,wang2025intentllm},
and out-of-distribution preferences \cite{he2022causpref}.
Graph interactions are also studied in click-through rate prediction
\cite{sang2024adagin}. These approaches leave open when disparities emerge
and which historical interactions contribute to them.

\subsection{Counterfactual and Causal Learning}
Counterfactual and causal learning explain model behavior by identifying how
outcomes change under hypothetical interventions
\cite{verma2024counterfactual,chu2024graph,behnam2024graph,zhao2024causality}.
Recommender explanations contrast factual and counterfactual outcomes or explore
recommendation paths
\cite{li2024attention,tan2021counterfactual,li2023reinforcement}.
Many graph explanation frameworks
\cite{ying2019gnnexplainer,yuan2020xgnn,lin2022orphicx}
assume a fixed graph, which limits their ability to trace unfairness through
evolving interactions. CLiF-DyG models temporal evolution through
counterfactual histories and uses edge-level scores to trace the sources of
unfairness in the model.
\section{Conclusion}
In this work, we present \textbf{CLiF-DyG}, a counterfactual framework for diagnosing evolving unfairness in dynamic graph learning. By constructing counterfactual histories, measuring factual-counterfactual discrepancies via energy distance, and identifying responsible temporal structures, CLiF-DyG provides both fairness improvement and interpretable diagnosis. Experiments demonstrate its competitive performance and ability to reveal the temporal origins of unfairness. Future work will extend CLiF-DyG to heterogeneous and large-scale dynamic graphs.

\section*{Acknowledgments}

This work was supported in part by the National Natural Science Foundation
of China (Grant No.62502204), the Natural Science Fund of Jiangsu Province
(Grant No. BK20251381), the Open Project Program of State Key Laboratory of
Novel Software Technology, Nanjing University (KFKT2025B14), the Fundamental
Research Funds for the Central Universities (NS2025041), Collaborative
Innovation Center of Novel Software Technology and Industrialization.
This work was partially supported by High Performance Computing Platform
of Nanjing University of Aeronautics and Astronautics.

\begingroup
\small
\bibliography{refs}
\endgroup

\clearpage

\end{document}